\documentclass[journal]{IEEEtran}
\IEEEoverridecommandlockouts

\usepackage{cite}
\usepackage[pdftex]{graphicx}
\usepackage{amsmath}
\usepackage{array}
\usepackage{url}
\usepackage{xcolor}
\usepackage[normalem]{ulem}
\usepackage{booktabs}
\usepackage{multirow}
\newif\ifshowold\showoldtrue 

\def\BibTeX{{\rm B\kern-.05em{\sc i\kern-.025em b}\kern-.08em
    T\kern-.1667em\lower.7ex\hbox{E}\kern-.125emX}}

\begin{document}

\title{A Federated, Segmentation-First Pipeline for Predicting Response to Neoadjuvant Chemotherapy in Breast Cancer Across Spanish Hospitals}

\author{
    \IEEEauthorblockN{
    Sebastian Ibarra\textsuperscript{1},
    Iratxe Moya\textsuperscript{1},
    Carlos Mart\'in-Isla\textsuperscript{1},
    Fotios Avgoustidis\textsuperscript{1},
    Alessandro Catanese\textsuperscript{5},
    Antonio Mariscal Mart\'inez\textsuperscript{5},
    Lu\'is Mart\'i Bonmat\'i\textsuperscript{2},
    Gloria Ribas Despuig\textsuperscript{2},
    Xavier Bargall\'o\textsuperscript{3},
    Santiago Frid\textsuperscript{3},
    Sergi Ganau\textsuperscript{3},
    Marcos Costilla\textsuperscript{4},
    Javier del Riego\textsuperscript{4},
    Mariona Quintana\textsuperscript{4},
    Oliver D\'iaz\textsuperscript{1},
    Karim Lekadir\textsuperscript{1,6}
    }
    \\
    \IEEEauthorblockA{\textsuperscript{1}\textit{Artificial Intelligence in Medicine Laboratory (BCN-AIM), Departament de Matem\`atiques i Inform\`atica, Universitat de Barcelona, Barcelona, Spain}}\\
    \IEEEauthorblockA{\textsuperscript{2}\textit{Biomedical Imaging Research Group (GIBI230), Instituto de Investigaci\'on Sanitaria La Fe, Valencia, Spain}}\\
    \IEEEauthorblockA{\textsuperscript{3}\textit{Hospital Cl\'inic of Barcelona, Barcelona, Spain}}\\
    \IEEEauthorblockA{\textsuperscript{4}\textit{Parc Taul\'i Hospital Universitari, Institut d'Investigaci\'o i Innovaci\'o Parc Taul\'i I3PT, Universitat Aut\`onoma de Barcelona, Sabadell, Spain}}\\
    \IEEEauthorblockA{\textsuperscript{5}\textit{Hospital Universitari Germans Trias i Pujol, Badalona, Spain}}\\
    \IEEEauthorblockA{\textsuperscript{6}\textit{Instituci\'o Catalana de Recerca i Estudis Avan\c{c}ats (ICREA), Barcelona, Spain}}\\
    \IEEEauthorblockA{sebastian.ibarra@ub.edu, imoya@ub.edu}
}

\maketitle

\begin{abstract}
Predicting pathological complete response (pCR) to neoadjuvant chemotherapy (NAC) from pre-treatment breast MRI remains challenging, with reported AUCs of 0.55--0.86 and limited cross-centre validation. Using the FUTURE-ES network, we present a fully automatic federated pipeline deployed across four Spanish hospitals: Hospital Cl\'inic Barcelona (HCB), Hospital Universitari La Fe (HULAFE), Parc Taul\'i (TAULI), and Germans Trias i Pujol (IGTP). Built on an in-house federated learning platform, the system combines federated nnU-Net tumour segmentation with federated pCR classification from clinical and radiomic features. We report practical challenges of real-world deployment, including variable MRI phase counts, heterogeneous hardware performance, and failed federation rounds that did not raise errors and required explicit safeguards. FednnU-Net, not yet converged, achieved a mean internal-validation DSC of 0.671 (n=163), while the combined clinical--radiomic pCR classifier achieved an internal-validation AUC of 0.829 on segmented tumours (n=474: 317 patients from three hospitals, evaluated over 30 seeds of stratified 20\% hold-out, plus 157 TAULI patients used only for validation). These results demonstrate the feasibility of decentralized AI for pre-treatment response prediction across hospitals, without claiming clinical validity.
\end{abstract}

\section{Introduction}

Breast cancer (BC) is the most frequently diagnosed malignancy among women worldwide, with an estimated 2.4 million new cases and 694,000 deaths in 2024 \cite{sung2024global}. Breast magnetic resonance imaging (MRI) is central to monitoring response to neoadjuvant chemotherapy (NAC), although response and treatment toxicity vary substantially between patients \cite{sidaway2020}. Reliable pre-treatment prediction of pathological complete response (pCR) could therefore enable more personalized treatment decisions, but no such tool is currently used routinely.

Radiomics-based artificial intelligence (AI) has shown potential for MRI-based pCR prediction, with reported pre-treatment AUCs of 0.55--0.86 \cite{zhou2020,drukker2019,li2021,liu2019}. However, existing studies are often based on limited cohorts, centralized data collection, and insufficient assessment of robustness, fairness, and clinical trustworthiness \cite{liu2019,granzier2021}. Federated learning (FL) enables collaborative model training without sharing patient data across institutions \cite{sandhu2023}. In this context, FednnU-Net extends the self-configuring nnU-Net framework to federated segmentation while maintaining performance comparable to centralized training \cite{skorupko2025}. Automated tumour segmentation combined with radiomics has also been explored for breast MRI pCR prediction, but reported accuracy remains modest (57\%) \cite{ioannidis2025}. These limitations motivate a modular approach that separates tumour localisation from outcome prediction. Furthermore, the FUTURE-AI guideline emphasizes trustworthy medical AI through Fairness, Universality, Traceability, Usability, Robustness, and Explainability across heterogeneous populations, equipment, and workflows \cite{lekadir2025}.

We present \textit{FUTURE-ES}, a federated breast MRI pipeline comprising (1) tumour segmentation, (2) radiomic feature extraction from the segmented tumour, and (3) pCR prediction using an interpretable classifier. This segmentation-first design enables independent validation and inspection of both tumour delineations and predictive features. To our knowledge, this is the first deployment of FednnU-Net in a live multi-hospital clinical federation rather than a controlled research testbed. Our contributions are: (i) deployment of a federated segmentation--radiomics--classification pipeline across Spanish hospitals; (ii) an interpretable segmentation-first architecture for pCR prediction; (iii) practical engineering insights from heterogeneous clinical environments; and (iv) preliminary segmentation and pCR prediction results.

\section{Materials}
The FUTURE-ES network currently comprises four Spanish hospital nodes (Table \ref{tab:cohorts}). Each node contributes breast MRI and, where available, pCR labels and clinical variables; segmentation masks, not available in all of the nodes, were used for FednnU-Net training only where present. This retrospective study used pseudonymised data under approval and internal data-sharing and joint controllership agreements established with each hospital; no patient data left the hospitals.

\begin{table}[htbp]
    \centering
    \caption{Case counts used at each pipeline stage across nodes (Train/Test: local 80/20 stratified split per seed)}.
    \label{tab:cohorts}
    \setlength{\tabcolsep}{3pt}\begin{tabular}{@{}llcccc@{}}
        \toprule
        \textbf{Node} & \textbf{Format} & \textbf{Seg. (N)} & \textbf{pCR (N)} & {\textbf{Train/Test}} & \textbf{pCR rate} \\
        \midrule
        HCB          & NIfTI             & 114 & 100 & 80/20 & $\sim$7\%\textsuperscript{a} \\
        HULAFE       & NIfTI             & 49  & 204 & 163/41 & $\sim$35\%\textsuperscript{b} \\
        TAULI & NIfTI             & --  & 157 & -- & $\sim$25.5\%\textsuperscript{c} \\
        IGTP         & DICOM$\to$NIfTI   & --  & 13  & 10/3 & $\sim$46\%\textsuperscript{d} \\
        \bottomrule
    \end{tabular}
    
    \footnotesize
    \textsuperscript{a} Informal per-case annotations, varying completeness.\quad
    \textsuperscript{b} Expert segmentations; segmentation and pCR cohorts disjoint.\quad
    \textsuperscript{c} No local segmentation model; pCR via clinical-only fallback.\quad
    \textsuperscript{d} No masks.
\end{table}

Table \ref{tab:cohorts} reports, for each node, the number of cases used at each stage of the pipeline: segmentation training and pCR classification, along with the resulting pCR rate. Note that the two stages are not nested: segmentation training is limited to cases with expert ground-truth masks, whereas pCR classification uses masks predicted by the already-trained FednnU-Net and is instead limited by the availability of paired imaging and clinical labels. This explains why HULAFE shows only 49 cases for segmentation but 204, a disjoint set, for pCR classification. TAULI, provided as harmonized NIfTI volumes, was used in full for validation of the subtraction preprocessing step; IGTP, lacking segmentation masks, was used only for pCR classification. At the other nodes, pCR labels follow each hospital's routine clinical assessment of response after chemotherapy, whereas IGTP's labels were derived retrospectively from the post-treatment pathology assessment (residual cancer burden and tumour and lymph-node staging).
This difference in local pCR prevalence between HCB and HULAFE is accounted for during classifier training via per-client class balancing (Section \ref{sec:classification}).

\section{Methods}

\subsection{Segmentation-first pipeline design}
Instead of predicting pCR directly from whole-breast MRI, the pipeline first trains a federated tumour segmentation model using the ground-truth segmentations available at each node. The tumour mask, obtained by running inference with this trained model, is used to derive a tumour-focused representation for a downstream pCR classifier. This design is motivated by the clinical understanding that pCR is driven primarily by tumour-level characteristics (morphology, size, enhancement pattern, and heterogeneity) rather than whole-breast appearance, and is expected to generalise more robustly across hospitals with differing acquisition protocols than a whole-image approach.

\subsection{Federated segmentation infrastructure}

Model updates are aggregated only when parameter names and shapes match, following the Federated Fingerprint Extraction and Asymmetric Federated Averaging strategies of FednnU-Net \cite{skorupko2025}, which account for site-specific nnU-Net self-configuration.

Deployment across real hospital infrastructure revealed two challenges. 

\textit{Variable phase counts.} DCE-MRI cases had different numbers of contrast phases (e.g., 106/114 HCB cases had six phases, with the remainder having 7--8). Since nnU-Net requires a fixed channel count, each run uses one operator-selected phase consistently across sites.

\textit{Synchronous rounds.} Because each round waits for all clients, differences in GPU speed can bottleneck the federation. Each client therefore benchmarks a few local iterations at startup and automatically adjusts its workload to a shared target duration.

\begin{figure}[t]
\centering
\includegraphics[width=\columnwidth]{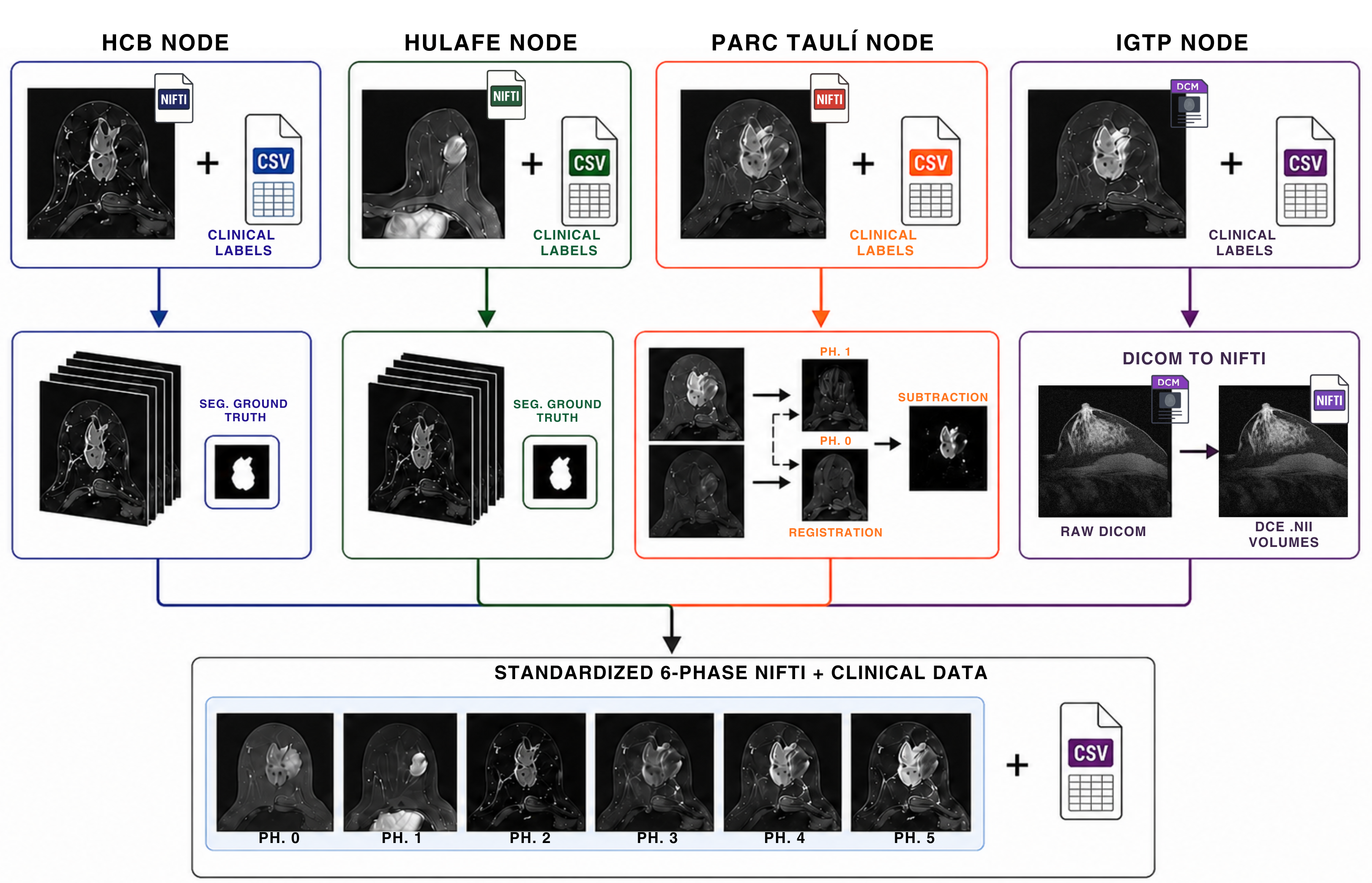}
\caption{Site-specific preprocessing paths converging on a common six-phase NIfTI structure across the four FUTURE-ES nodes.}
\label{fig:preprocessing}
\end{figure}

\begin{table*}[t]
    \centering
    \caption{Dataset fingerprint summary for the four federated sites.}
    \label{tab:data-summary}
    \scriptsize
    \begin{tabular}{@{}lcccc@{}}
        \toprule
        \textbf{Property} & \textbf{HCB} & \textbf{HULAFE} & \textbf{TAULI} & \textbf{IGTP} \\
        \midrule
        Slice count (voxels)               & 90 (60--232)      & 192 (98--192)     & 64 (56--88)        & 176 (156--220) \\
        In-plane dim.\ A (voxels)          & 448 (256--574)    & 487 (376--505)    & 351 (255--575)     & 508 (492--512) \\
        In-plane dim.\ B (voxels)          & 492 (256--576)    & 512 (501--512)    & 576 (352--640)     & 512 (509--815) \\
        \midrule
        Slice spacing (mm)                 & 2.00 (0.80--2.20) & 1.00 (0.90--1.80) & 2.20 (1.80--2.90)  & 1.00 (1.00--1.00) \\
        In-plane spacing (mm)              & 0.75 (0.62--1.08) & 0.63 (0.59--0.74) & 0.59 (0.47--1.05)  & 0.68 (0.43--0.86) \\
        \midrule
        Intensity mean (a.u.)              & 885.3 & 1565.2 & 465.0 & 663.7 \\
        Intensity std (a.u.)               & 734.1 & 535.9  & 200.6 & 356.4 \\
        \bottomrule
    \end{tabular}
\end{table*}

\subsection{Site-specific preprocessing}
Beyond the phase-selection and format conversion common to all sites, acquisition parameters varied substantially across nodes (Table~\ref{tab:data-summary}), including a three-fold difference in mean intensity between TAULI and HULAFE. At TAULI, non-fat-suppressed acquisitions were converted to a fat-suppressed-equivalent representation via rigid registration between pre- and post-contrast phases followed by voxel-wise subtraction; the result was checked locally on 311/323 cases as recovering tumour-vessel conspicuity, without any formal reader or inter-reader protocol, since it's a federated setting. At IGTP, raw PACS DICOM exports were converted to NIfTI directly from source, each containing several co-acquired, non-diagnostic series (localizers, T2/T1 structural, multi-b-value diffusion) alongside the true dynamic contrast-enhanced series, identified automatically as the largest group of 3D volumes sharing an identical voxel matrix per visit. Figure~\ref{fig:preprocessing} summarises the resulting preprocessing paths across all four sites.

\subsection{Transfer learning}
To improve convergence and compensate for the relatively small cohort available at each federated site, the segmentation model is initialized from the publicly available pretrained nnU-Net weights released with the MAMA-MIA breast DCE-MRI benchmark dataset \cite{garrucho2025}. As the pretrained and target architectures may differ slightly, compatible layers are initialized using best-effort weight matching. During fine-tuning, all pretrained layers are frozen except for the final segmentation layers, allowing each federated node to efficiently adapt the model to its local data while preserving the robust representations learned from the large multicenter pretraining dataset. No HCB patient is part of MAMA-MIA.

\subsection{pCR classification pipeline}
\label{sec:classification}

The pCR classifier operates downstream of a frozen segmentation model. PyRadiomics shape, texture, and intensity features are extracted from the predicted tumour ROI and used to train a lightweight logistic regression or MLP classifier in a federated setting. This design favours stability and interpretability given the small per-site cohorts (Table \ref{tab:cohorts}).

Each client splits its patients 80/20 at patient level, stratified by pCR status, for each of 30 seeds (Table~\ref{tab:cohorts}); each patient contributes a single pre-treatment examination (phase 5). To address site-specific class imbalance, minority-class oversampling and feature standardisation are applied locally to the training portion only, while the pre-oversampling case counts are retained for cross-site aggregation weighting. Elastic-net regularisation is used for feature selection, with classifier-specific importance for the MLP to preserve non-linear feature interactions.

Feature selection showed that all radiomic features contributed to the best performance, whereas only nine clinical features were relevant. The most informative clinical variables included ER\%, PR\%, Ki-67\%, tumour grade, ER/PR/HR/HER2 status, and Luminal A subtype, while the most important radiomic features were \textit{glszm\_ZoneVariance}, \textit{glszm\_SmallAreaLowGrayLevelEmphasis}, and \textit{glszm\_SmallAreaHighGrayLevelEmphasis}.

\begin{figure*}[t]
\centering
\includegraphics[width=0.9\textwidth]{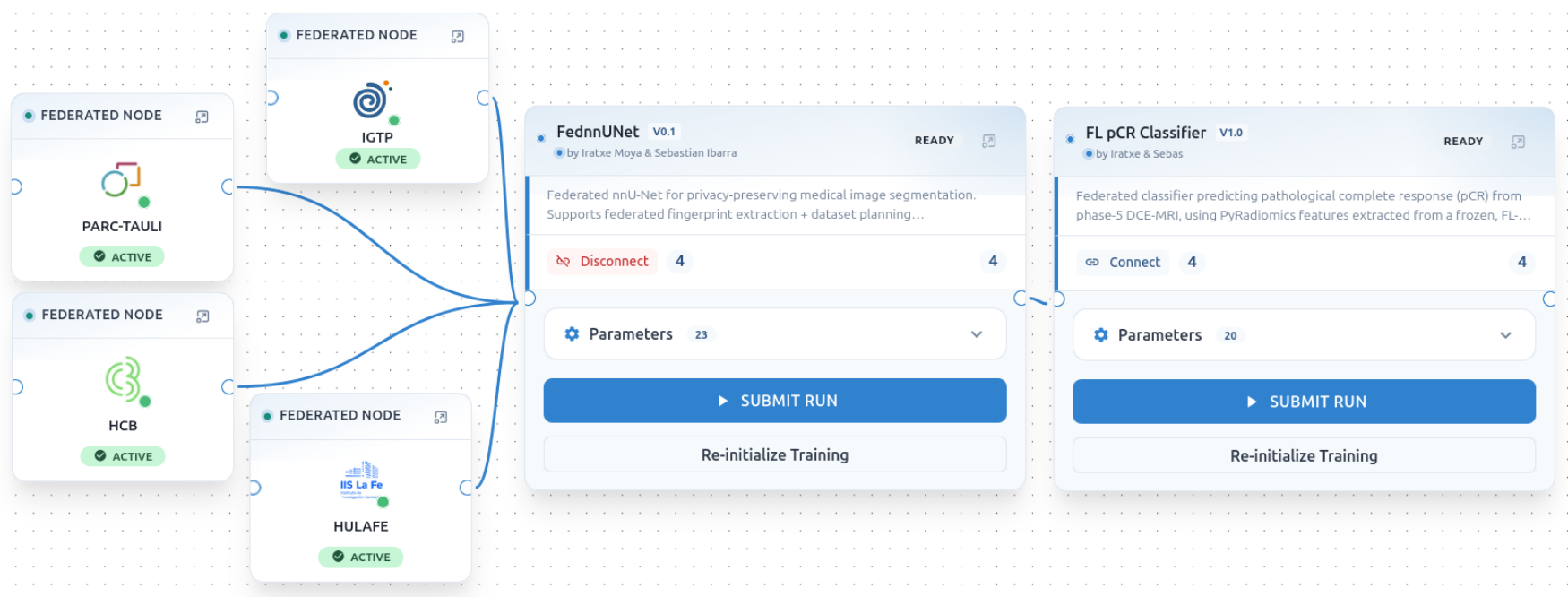}
\caption{Federated learning workflow across the four FUTURE-ES nodes. HCB, HULAFE, TAULI, and IGTP locally retain their data and participate in task-specific federated training. FednnU-Net is trained using the two nodes containing expert segmentation masks (HCB and HULAFE), while all four nodes contribute to federated pCR classification using imaging-derived features and clinical variables.}
\label{fig:federated_workflow}
\end{figure*}

\section{Results}
\label{sec:results}

\subsection{Segmentation}

Federated segmentation reached a smoothed foreground Dice of approximately 0.68 by epoch 100, although training had not fully converged and the small validation sets (approximately 10 HULAFE and 23 HCB cases) introduce substantial variance.

\begin{table}[htbp]
    \centering
    \footnotesize
    \caption{Cross-site segmentation matrix.}
    \label{tab:crossnode-matrix}
    \renewcommand{\arraystretch}{1.15}
    \begin{tabular}{@{}lccc@{}}
        \toprule
        \scriptsize\textbf{Trained $\downarrow$ / Eval. $\rightarrow$} & \textbf{HCB} & \textbf{HULAFE} & \textbf{Avg.} \\
        \midrule
        \multirow{3}{*}{HCB} & \textbf{Dice 0.685} & Dice 0.643 & Dice 0.664 \\
         & \textbf{Recall 0.739} & Recall 0.886 & Recall 0.813 \\
        \midrule
        \multirow{3}{*}{HULAFE} & Dice 0.287 & \textbf{Dice 0.877} & Dice 0.582 \\
         & Recall 0.615 & \textbf{Recall 0.868} & Recall 0.742 \\
        \midrule
        \multirow{3}{*}{Federated} & Dice 0.597 & Dice 0.745 & \textbf{Dice 0.671} \\
         & Recall 0.691 & Recall 0.915 & \textbf{Recall 0.803} \\
        \bottomrule
    \end{tabular}
\end{table}

Cross-site evaluation shows strong site dependence. The HULAFE-only model achieves high local Dice (0.88) but drops to 0.29 on HCB, whereas the HCB-only model remains more stable across sites (0.68 vs. 0.64). The federated model achieves the highest average Dice (0.67), mitigating the poor cross-site generalization observed for HULAFE-only training.

\subsection{pCR classification}

\begin{table}[htbp]
    \centering
    \caption{Federated classification performance by feature set. Internal-validation metrics are averaged across 30 seeds at the best validation round (selected on the same 20\% fold).}
    \label{tab:pcr_results}
    \begin{tabular}{@{}lccc@{}}
        \toprule
        \textbf{Feature set} & \textbf{AUC} & \textbf{Sens.} & \textbf{Spec.}\\
        \midrule
        Clinical only & 0.767 & 0.928 & 0.408 \\
        Image only & 0.540 & 0.453 & 0.596 \\
        Combined & 0.829 & 0.879 & 0.569 \\
        \bottomrule
    \end{tabular}
\end{table}

Clinical variables provided most of the discriminative signal, with nine selected features achieving an AUC of 0.767 and stable performance across rounds and seeds. In contrast, radiomics features alone performed poorly (AUC 0.540), while combining clinical and image-derived features achieved the highest internal-validation AUC (0.829), supporting feature fusion for federated pCR prediction and the findings of previous radiomics studies \cite{zhou2020,drukker2019,li2021}. With pCR as the positive class, the classification threshold was lowered from 0.5 to 0.3 to reduce false negatives (missed responders), an operating-point choice rather than a clinical decision rule (Tables~\ref{tab:pcr_results} and~\ref{tab:confusion_matrix}).

Since not every site can provide tumour masks, patients without a usable segmentation are classified with clinical variables alone instead of being excluded; at TAULI, which has no local segmentation model, this applies to the whole cohort ($n=157$). In a preliminary single-split evaluation (40 pCR-positive), this clinical-only classifier reached a sensitivity of 0.95 and a specificity of 0.60. Given the split-to-split instability described in Section~\ref{sec:discussion}, we report this only as an indication that the pathway is functional, supporting the Usability principle of FUTURE-AI \cite{lekadir2025}.

\begin{table}[ht]
\centering
\caption{Mean confusion matrix over 30 seeds (about 64 test patients per seed, pooled) at the last round, without round selection.}
\label{tab:confusion_matrix}
\begin{tabular}{lcc}
\toprule
 & \textbf{Predicted +} & \textbf{Predicted --} \\
\midrule
\textbf{Actual +} & 12.6 (TP) & 3.4 (FN) \\
\textbf{Actual --} & 15.9 (FP) & 32.1 (TN) \\
\bottomrule
\end{tabular}
\end{table}

\section{Discussion}
\label{sec:discussion}
Moving federated learning from curated research cohorts to a live, multi-hospital clinical network surfaces challenges that are easy to underestimate in a purely methodological setting. Segmentation ground truth is available at only two of four hospitals, the curated cohorts are an order of magnitude smaller than each site's raw imaging holdings (Table \ref{tab:cohorts}), local pCR prevalence differs nearly five-fold between sites, and per-site hardware speed differences of 4--6$\times$ can stall the whole federation's training schedule if left unaddressed, in line with the Universality and Robustness guidelines of FUTURE-AI \cite{lekadir2025}. We view documenting and addressing this heterogeneity as a central contribution of this work, alongside the infrastructure and the preliminary results.

An earlier evaluation of the pCR classifier using only radiomics features and a single train/test split showed AUC varying substantially with the random seed, driven by how few pCR-positive cases happened to land in a given test split. Repeating this evaluation across 30 seeds resolved the concern: the feature sets reported in Table \ref{tab:pcr_results} show only minor round-to-round and seed-to-seed drift once evaluated properly, confirming that the earlier instability was a small-sample evaluation artefact rather than a property of the underlying models. Remaining limitations are the internal-validation design, site-level confounding (pCR prevalence of 7--46\% alongside acquisition differences) and the small IGTP cohort.

\section{Conclusion and Future Work}
\label{sec:conclusion}
We have described the design, deployment status, and preliminary results of a federated, segmentation-first pipeline for breast MRI analysis and pCR prediction across Spanish hospitals, built on Fedder, the federated learning platform developed by our group\cite{martin2025} and inspired by the FednnU-Net methodology. Its contribution is deployment feasibility; the results are internally validated and preliminary, not a clinical validation. We aim to reach usable performance on non-contrast (phase 0) imaging, addressing multi-phase and longitudinal analysis (repeated examinations per patient), together with leave-one-hospital-out and per-site evaluation, calibration, statistical comparison of feature sets, and exploring shared-encoder, multitask federated architectures. 

\section*{Acknowledgment}
This work was funded by FUTURE-ES (PID2021-126724OB-I00), Ministry of Science, Innovation and Universities of Spain, and by the EU Horizon Europe project RadioVal (grant agreement No 101057699). We thank Fedder for providing the orchestration platform underlying all federated experiments, and the Departments of Radiology and Clinical Informatics at Hospital Cl\'inic de Barcelona, the Biomedical Imaging Research Group (GIBI230) at Instituto de Investigaci\'on Sanitaria La Fe, the Department of Radiology (Women's Imaging) and the Laboratori d'Imatge M\`edica Digital at Parc Taul\'i Hospital Universitari, and Hospital Germans Trias i Pujol for their contributions to the federated nodes and data.

\end{document}